\documentclass[10pt,twocolumn,letterpaper]{article}

\usepackage[pagenumbers]{cvpr}

\definecolor{cvprblue}{rgb}{0.21,0.49,0.74}
\usepackage[pagebackref,breaklinks,colorlinks,allcolors=cvprblue]{hyperref}
\usepackage{amsmath}
\usepackage[utf8]{inputenc}
\usepackage[T1]{fontenc}
\usepackage{url}
\usepackage{booktabs}
\usepackage{amsfonts}
\usepackage{graphicx}
\usepackage{adjustbox}
\usepackage{nicefrac}
\usepackage{microtype}
\usepackage[table]{xcolor}
\usepackage{graphicx}
\usepackage{array}
\usepackage{comment}
\usepackage{placeins}
\usepackage{mathtools}
\usepackage{wrapfig}
\usepackage{booktabs}
\usepackage{cuted}
\usepackage{caption}
\usepackage{hyperref}
\usepackage[all]{hypcap}
\def\confName{CVPR}
\def\confYear{2027}

\title{A2O: Asset-to-Occupancy for Vision-Only Semantic 3D Occupancy Auto-Labeling}

\author{
Konyul Park$^{*}$ \quad Daehun Kim$^{*}$ \quad Joonwon Choi \quad Jun Won Choi$^{\dagger}$\\
Seoul National University, Republic of Korea\\
{\tt\small \{kypark, dhkim, jwchoi\}@adr.snu.ac.kr \quad junwchoi@snu.ac.kr}\\
{\small Project page: \url{https://daehunkim1029.github.io/A2O-Page/}}
}

\begin{document}
\maketitle
\renewcommand{\thefootnote}{\fnsymbol{footnote}}
\footnotetext[1]{Equal contribution.}
\footnotetext[2]{Corresponding author.}
\renewcommand{\thefootnote}{\arabic{footnote}}
\begin{strip}
  \centering
  \includegraphics[width=1.0\textwidth]{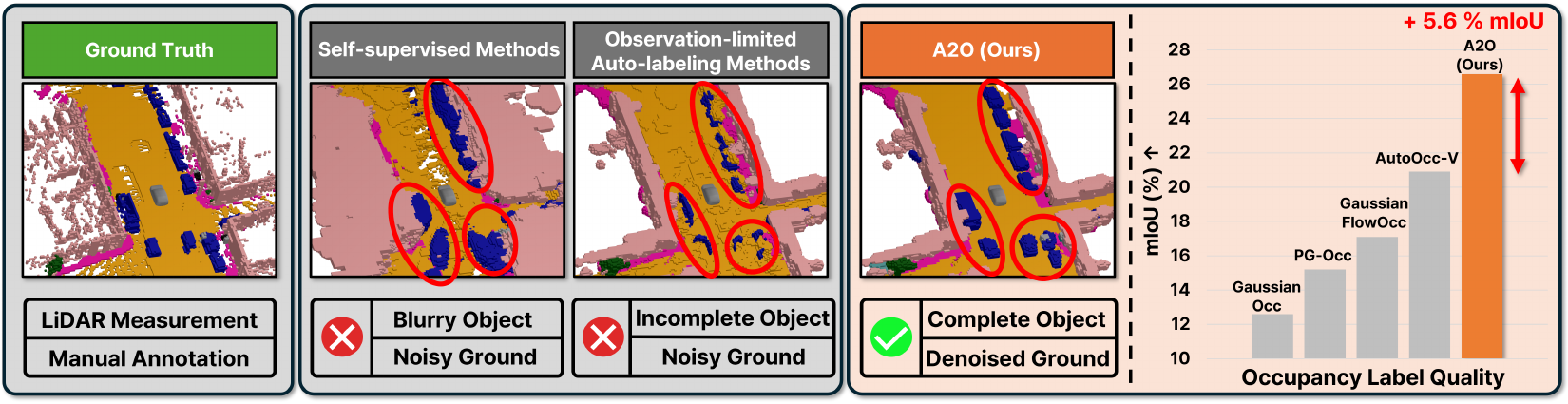}
  \captionsetup{hypcap=false}
\captionof{figure}{\textbf{Comparison of occupancy labels.}
Left: Ground truth, self-supervised methods~\cite{gaussianflowocc,gaussianocc}, observation-limited auto-labeling methods~\cite{autoocc,shelfocc}, and A2O.
Self-supervised methods produce blurry object geometry due to ambiguous rendering supervision, while auto-labeling methods yield incomplete objects from partial observations.
Both suffer from noisy ground surfaces.
In contrast, A2O recovers complete object shapes and denoised ground surfaces, achieving the highest annotation mIoU among camera-only methods (right).
}
  \captionsetup{hypcap=true}
  \label{fig:teaser}
  \vspace{-4mm}
\end{strip}

\begin{abstract}
Vision-only automatic annotation has emerged as a scalable alternative to LiDAR-based manual labeling for 3D semantic occupancy. However, existing methods struggle to recover complete object geometry under occlusion and limited viewpoints, producing incomplete labels for downstream occupancy learning. In this paper, we propose Asset-to-Occupancy (A2O), a novel automatic annotation framework that leverages image-to-3D models to obtain complete object geometry in dynamic driving scenes. Since the generated assets already provide the full shape of each object, the remaining problem is to determine their metric scale and pose in the scene, which we address in a coarse-to-fine manner. Specifically, Surface-Anchored Asset Alignment
(SA$^3$) initializes the scale and pose of each asset from the partially observed surface, and Asset-Level Gaussian Optimization (ALGO) refines its pose through image-space supervision and its scale through temporal consistency, preserving the generated shape. Structure-aware Occupancy Splatting (SOS) then voxelizes the aligned assets together with the static scene, giving priority to objects and keeping a thin ground surface. On the Occ3D-nuScenes benchmark, A2O achieves state-of-the-art annotation quality among camera-only methods, outperforming the previous best method by 5.64\% mIoU. Furthermore, an occupancy model trained on A2O-generated labels outperforms its counterpart trained on existing auto-generated labels by 3.74\% mIoU.
\end{abstract}

\section{Introduction}
\label{sec:intro}

3D semantic occupancy provides a fundamental representation for autonomous driving and robotics, enabling comprehensive scene understanding for reliable planning and navigation. However, learning dense 3D occupancy typically requires accurate ground-truth annotations. Existing approaches~\cite{surroundocc, openocc, openoccupancy, occ3d, semantickitti} obtain such annotations from LiDAR measurements combined with manually labeled semantics. While these pipelines provide high-quality geometric and semantic supervision, they incur substantial annotation costs and rely on LiDAR-equipped platforms.
To alleviate these limitations, recent vision-based approaches~\cite{selfocc, occnerf, gaussianocc, gaussianflowocc, langocc, shelfocc, autoocc} have explored learning 3D semantic occupancy from images without requiring manually annotated 3D ground truth, often leveraging geometric and semantic priors from foundation models~\cite{unidepth, metric3d, mapanything, groundedsam, odise, catseg}.

Accurate reconstruction of dynamic objects is essential for 3D semantic occupancy estimation, as these objects provide critical information for autonomous driving. Despite recent advances, existing camera-based methods struggle to recover complete 3D geometry of dynamic objects due to occlusion and limited viewpoints.
As illustrated in Fig.~\ref{fig:teaser}, self-supervised methods~\cite{selfocc, occnerf, gaussianocc, gaussianflowocc, langocc} that rely solely on rendering-based supervision often produce blurry geometry smeared along viewing rays, as image-based losses provide limited constraints on unobserved regions. Auto-labeling methods~\cite{autoocc, shelfocc} that construct 3D annotations by lifting and temporally accumulating depth predictions yield sharper geometry but remain largely limited to observed surfaces. Occlusion and restricted viewpoints leave substantial portions of objects unobserved, while object motion further complicates the temporal aggregation of observations. Consequently, even after temporal alignment, unobserved regions remain insufficiently constrained, resulting in incomplete or distorted 3D geometry.

These limitations are particularly problematic for automatic occupancy annotation, where incomplete or distorted dynamic object geometry serves as supervision for downstream occupancy models. Training on such annotations may cause occupancy models to inherit these geometric deficiencies rather than learn to infer occluded structures. This motivates the use of object-level shape priors to recover complete 3D geometry beyond observed surfaces.

To address these limitations, we leverage pretrained image-to-3D models to recover complete 3D geometry of dynamic objects. These models~\cite{sam3d, slat, asset_harvester, hunyuan3d-2, gena3d, amodal3r} have learned rich object-level shape priors from synthetic 3D object data and real-world images, enabling the reconstruction of 3D object geometry beyond directly observed surfaces.  Based on this idea, we introduce Asset-to-Occupancy (A2O), a camera-only framework for automatic 3D semantic occupancy annotation in dynamic driving scenes. A2O is inspired by human perception, which infers the complete shape of an object from partial observations based on prior knowledge. A2O reconstructs 3D object assets from camera observations and integrates them into a 3D occupancy representation of the static environment, yielding a more complete representation of the driving scene.

However, pretrained image-to-3D models~\cite{sam3d, slat, asset_harvester, hunyuan3d-2, gena3d, amodal3r} typically generate 3D object assets in a normalized space, without preserving their actual spatial configurations in the driving scene. Therefore, it is critical to accurately align these assets with the observed scene in terms of scale, orientation, and 3D position. To this end, we adopt a coarse-to-fine alignment strategy consisting of Surface-Anchored Asset Alignment (SA$^3$) followed by Asset-Level Gaussian Optimization (ALGO).

For coarse alignment, SA$^3$ estimates the metric scale and pose of each generated asset from partially observed 3D points. Since these points represent only the camera-facing surface of an object, SA$^3$ anchors the asset to the observed surface rather than aligning their entire geometries. Specifically, it first calibrates the asset scale using the observed object height and then generates two pose hypotheses by aligning the camera-facing corners of the asset and point bounding boxes in the bird's-eye view. Each hypothesis is refined using point correspondences, and the one that best encloses the observed points is selected (Fig.~\ref{fig:sa3}). This surface-anchored alignment places the unobserved portion of the asset behind the observed surface, preserving its complete geometry.

Although SA$^3$ provides an initial estimate of each asset's scale and pose, further refinement is needed to accurately align it with the observed scene. Conventional Gaussian optimization~\cite{gaussian_splatting} independently updates individual Gaussians based on image-space supervision, which can distort object geometry when only partial observations are available. To overcome this limitation, we introduce ALGO, which treats each asset as a rigid entity and refines only its pose through differentiable rendering. The optimization is guided by depth, semantic, and silhouette supervision, while a temporal consistency constraint encourages assets of the same object to maintain a consistent scale across frames. We further decouple the optimization of static Gaussians and dynamic assets to prevent interference between them. In this way, ALGO improves asset alignment while preserving the complete geometry provided by the image-to-3D prior.

Finally, we introduce Structure-aware Occupancy Splatting (SOS) to convert the optimized Gaussians into semantic occupancy labels. Conventional Gaussian-to-voxel splatting accumulates Gaussian contributions without accounting for scene structure, which can cause dynamic objects to be obscured by accumulated static geometry and ground surfaces to become artificially thick due to depth noise. To address these issues, SOS incorporates two structural constraints. First, it voxelizes dynamic assets and static Gaussians separately, giving priority to dynamic objects in overlapping voxels. Second, it constrains ground occupancy around the estimated ground surface to suppress vertical spreading caused by depth noise. These constraints preserve object geometry and produce cleaner ground surfaces in the resulting occupancy labels.

We evaluate A2O on Occ3D-nuScenes~\cite{occ3d} using only camera images. A2O achieves state-of-the-art annotation quality, outperforming AutoOcc~\cite{autoocc} by 5.64\% mIoU, a 27.0\% relative improvement. Furthermore, an occupancy model trained on A2O-generated labels outperforms its counterpart trained on ShelfOcc~\cite{shelfocc} labels by 3.74\% mIoU, demonstrating the effectiveness of our annotations for downstream occupancy learning. Our main contributions are summarized as follows:
\begin{itemize}
\item We propose A2O, a vision-only automatic semantic occupancy annotation framework that leverages pretrained image-to-3D models to recover complete object geometry beyond observed surfaces.
\item We develop a coarse-to-fine alignment strategy that estimates the scale and pose of generated 3D assets from partial observations while preserving their complete geometry through asset-level optimization.
\item We introduce SOS, a structure-aware voxelization method that preserves dynamic object geometry and suppresses ground noise through dynamic-object prioritization and ground surface constraints.
\item A2O achieves state-of-the-art performance on Occ3D-nuScenes among camera-only methods, improving both annotation quality and downstream occupancy prediction.
\end{itemize}

\section{Related Work}
\begin{figure*}[!t]
  \centering
  {\includegraphics[width=1.0\textwidth]{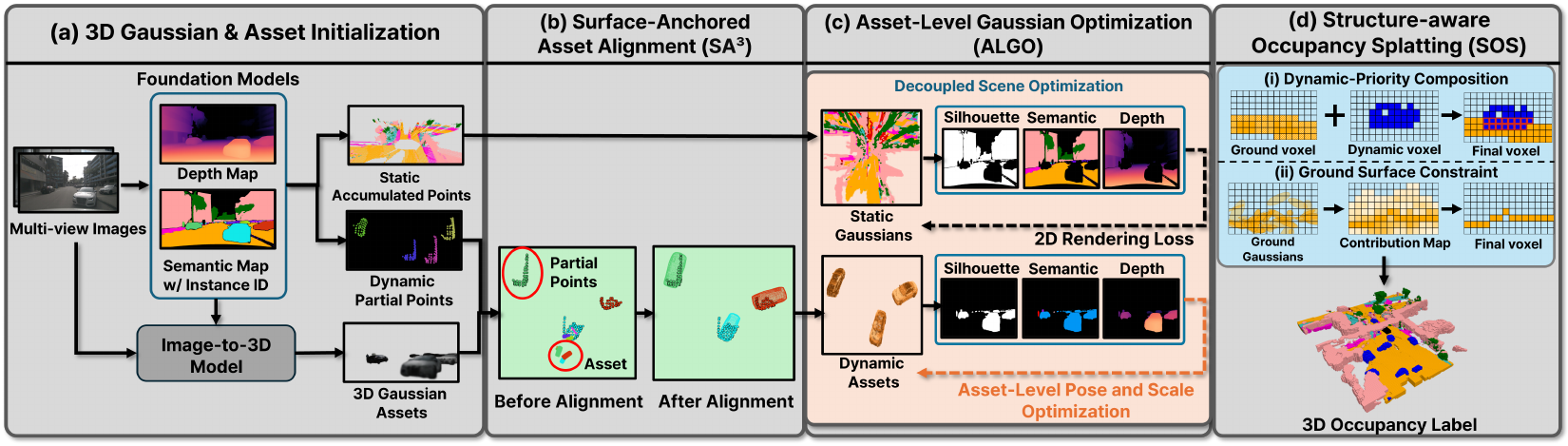}}
\caption{\textbf{Overview of the proposed A2O framework.}
(a) Static Gaussians are initialized from depth and semantic predictions, while complete Gaussian assets for dynamic objects are generated using an image-to-3D model.
(b) SA$^3$ initializes each asset's scale and pose by anchoring it to the observed surface.
(c) ALGO separately optimizes static Gaussians and dynamic assets through 2D rendering supervision, refining asset poses while preserving their shapes and enforcing temporal scale consistency.
(d) SOS converts the optimized Gaussians into occupancy labels through dynamic-object prioritization and ground surface constraints.}
\label{fig:method}
  \label{method}
  \vspace{-4.5mm}
\end{figure*}

\subsection{Vision-only 3D Occupancy Estimation}  

3D occupancy estimation predicts the occupancy state and semantic class of each voxel in 3D space, enabling dense 3D scene understanding for autonomous driving. %
SelfOcc~\cite{selfocc} adopts an SDF-based scene representation, while OccNeRF~\cite{occnerf} parameterizes occupancy fields for unbounded scenes. GaussianOcc~\cite{gaussianocc} employs Gaussian splatting for efficient, fully self-supervised training. GaussianFlowOcc~\cite{gaussianflowocc}
represents the scene with 3D Gaussians and estimates their temporal
flow to handle dynamic objects, and PG-Occ~\cite{pgocc} progressively densifies text-aligned Gaussians for open-vocabulary occupancy prediction. 
AutoOcc~\cite{autoocc} combines vision-language-guided Gaussian optimization with cumulative Gaussian-to-voxel splatting. ShelfOcc~\cite{shelfocc} replaces rendering-based supervision with native 3D pseudo-labels, constructed by accumulating filtered static points over time and adding frame-wise dynamic points. 

\subsection{Image-to-3D Models}  
Image-to-3D models generate high-fidelity 3D assets from images. TRELLIS~\cite{slat} generates a sparse structure and then local latents encoding geometry and appearance, both via rectified flow, which can be decoded into 3D Gaussians or meshes. Hunyuan3D 2.0~\cite{hunyuan3d-2} generates an untextured mesh, then synthesizes textures using mesh geometry and the input image.
SAM 3D~\cite{sam3d} combines object cues and scene context to recover complete object geometry, texture, and camera-relative layout. Amodal3R~\cite{amodal3r} guides a pretrained 3D generator with visibility and occlusion masks, while GENA3D~\cite{gena3d} combines 2D amodal completion with partial geometry from input images.  Asset Harvester~\cite{asset_harvester} extends this to driving scenes, synthesizing consistent multi-view images from sparse observations to reconstruct complete Gaussian assets for simulation. These models provide complete object shapes, but not their metric scale and pose in the scene. A2O builds on such priors and focuses on placing
the generated assets in the scene for occupancy annotation.

\section{Method}
\label{method}

\subsection{Overview}
\label{sec:overview}
Fig.~\ref{fig:method} illustrates the overall pipeline of A2O.
Given multi-camera images, camera parameters, and ego poses, A2O generates per-frame 3D semantic occupancy labels in four stages. First, static Gaussians are initialized from depth and semantic predictions, while complete Gaussian assets are generated for dynamic objects. Next, \textbf{SA$^3$} anchors each asset to its partially observed surface to estimate its initial metric scale and pose. \textbf{ALGO} then refines the scene through 2D rendering supervision while preserving the complete asset geometry. Finally, \textbf{SOS} converts the optimized Gaussians into occupancy labels by prioritizing dynamic objects and constraining the ground to a thin surface.

\subsection{3D Gaussian and Asset Initialization}
\label{sec:init}
\paragraph{3D Gaussian Initialization.} We construct semantic 3D points from multi-view images. For each frame $t$ and camera $c$, we are given an image $I_{t,c}$, camera intrinsics $\mathbf{K}_{t,c}$, and a camera-to-scene transformation $\mathbf{T}_{t,c}$. We predict a metric depth map $D_{t,c}$ using a depth foundation model~\cite{unidepth} and discard pixels near depth discontinuities to reduce depth errors. An open-vocabulary segmentation model~\cite{groundedsam} produces semantic masks $\mathcal{M}_{t,c}=\{(m_{t,c}^{j},y_{t,c}^{j})\}_{j}$ using class-name prompts, where dynamic objects are segmented per instance. Each pixel $(u,v)$ with valid depth inside a mask $m_{t,c}^{j}$ is back-projected as $\mathbf{x}=\mathbf{T}_{t,c}\big(D_{t,c}(u,v)\mathbf{K}_{t,c}^{-1}[u,v,1]^{\top}\big)$ and assigned the semantic class $y_{t,c}^{j}$ and frame index $t$. The resulting points form a semantic point set $\mathcal{P}$.

We divide $\mathcal{P}$ into static and dynamic point sets, $\mathcal{P}_{\mathrm{sta}}$ and $\mathcal{P}_{\mathrm{dyn}}$. Static points are accumulated across the sequence in the scene coordinate system, while dynamic points are retained per frame to avoid smearing moving objects along their trajectories. Both point sets are voxel-downsampled, retaining one representative point per voxel. Each point in $\mathcal{P}_{\mathrm{sta}}$ is then initialized as a 3D Gaussian~\cite{gaussian_splatting}, $G_i=(\boldsymbol{\mu}_i,\alpha_i,\mathbf{s}_i,\mathbf{r}_i,\mathbf{f}_i)$, where $\boldsymbol{\mu}_i$, $\alpha_i$, $\mathbf{s}_i$, $\mathbf{r}_i$, and $\mathbf{f}_i$ denote its center, opacity, scale, rotation, and semantic logits, respectively. These Gaussians form $\mathcal{G}_{\mathrm{sta}}$.

\paragraph{3D Asset Generation.}
The dynamic points $\mathcal{P}_{\mathrm{dyn}}$ capture only camera-visible surfaces, leaving object geometry incomplete. To recover complete object shapes, we use a pretrained image-to-3D model~\cite{sam3d}. For each dynamic instance, the model takes an image $I_{t,c}$ and its mask $m_{t,c}^{j}$ to generate a Gaussian asset $\mathcal{A}_{t,c}^{j}$. Each asset consists of 3D Gaussians, inherits the semantic class $y_{t,c}^{j}$, and is associated with frame $t$. Further details on the Gaussian parameters of both static Gaussians and dynamic assets are provided in the supplementary material.
Since assets are generated independently for each camera view, overlapping views may produce duplicate assets.
To identify duplicates, we project the pixels of $m_{t,c}^{j}$ into camera $c'$ using $D_{t,c}$ and find the mask $m_{t,c'}^{j'}$ with the largest overlap.
If the two masks select each other through bidirectional matching, we retain only the asset generated from the larger mask.
The resulting assets provide complete object geometry but require alignment with the metric scene, which is addressed by SA$^3$ (Sec.~\ref{sec:sa3}).

\subsection{Surface-Anchored Asset Alignment (SA$^3$)}
\label{sec:sa3}
\begin{figure}[h]
\vspace{-2mm}
    \centering
    \includegraphics[width=0.9\columnwidth]
    {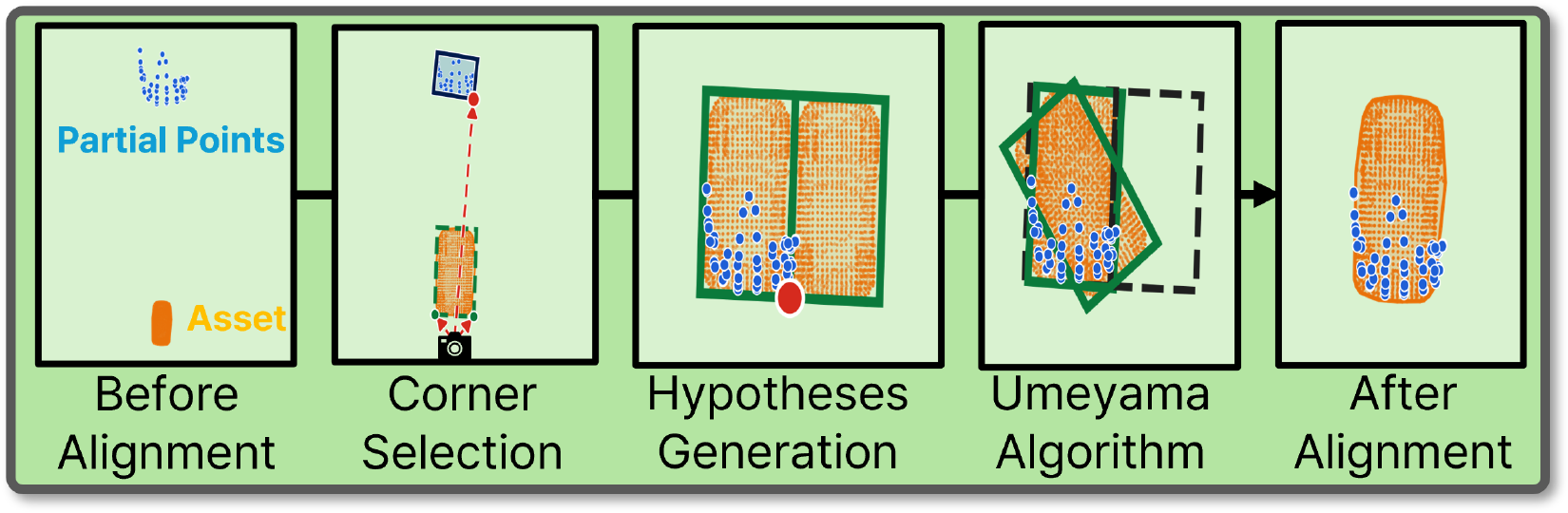}
    \caption{\textbf{Alignment process of SA$^3$.}}
\label{fig:sa3}
\vspace{-6mm}
\end{figure}

SA$^3$ estimates the initial metric scale and pose of each Gaussian asset $\mathcal{A}_{t,c}^{j}$ from partial observations, as illustrated in Fig.~\ref{fig:sa3}. While 3D detectors could provide such estimates, they require 3D box annotations for training, conflicting with our annotation-free setting. We therefore rely on the partial points of each object in $\mathcal{P}_{\mathrm{dyn}}$.
However, conventional registration methods, such as bounding-box alignment~\cite{any6d} or ICP~\cite{icp}, can misalign complete assets because the observed points cover only camera-visible surfaces.

SA$^3$ instead exploits geometric cues that remain reliable under partial observation. For scale estimation, we use the observed object height, which is often more reliable than its length or width under partial observation. For pose estimation, we leverage the observation that visible points lie on camera-facing surfaces, while the unobserved object volume extends away from the camera. Based on this insight, we generate pose hypotheses by anchoring the camera-facing boundary of each asset to that of its partial points. We then refine each hypothesis and select the one that best covers the observed points. In the following, we omit the indices $t$, $c$, and $j$ and consider a single asset $\mathcal{A}$.

\paragraph{Scale Calibration.} We first extract the partial points $\mathcal{Q}$ associated with the asset mask $m$ from $\mathcal{P}_{\mathrm{dyn}}$ and remove residual noise using DBSCAN~\cite{dbscan}. We then uniformly scale the asset by $\gamma=h_{\mathcal{Q}}/h_{\mathcal{A}}$, where $h_{\mathcal{Q}}$ and $h_{\mathcal{A}}$ denote the vertical extents of $\mathcal{Q}$ and $\mathcal{A}$, respectively. Scaling is performed about the asset center $\mathbf{c}_{\mathcal{A}}$, defined as the mean of its Gaussian centers, to preserve its center position.

\paragraph{Surface-Anchored Pose Hypotheses.}
Assuming objects stand upright, we estimate the horizontal position and yaw of the scaled asset, initializing its yaw from the image-to-3D model~\cite{sam3d}.
We project the Gaussian centers of $\mathcal{A}$ and the points in $\mathcal{Q}$ onto the horizontal plane and fit PCA-based oriented bounding boxes $B_{\mathcal{A}}$ and $B_{\mathcal{Q}}$. Let $\mathbf{p}^{*}$ be the corner of $B_{\mathcal{Q}}$ closest to the camera, approximating the camera-facing boundary of the observed points. Since the unobserved object volume extends away from the camera, we anchor either of the two camera-facing corners $\mathbf{b}_1$ and $\mathbf{b}_2$ of $B_{\mathcal{A}}$ to $\mathbf{p}^{*}$, yielding two translation hypotheses:
\begin{equation}
\mathbf{d}_k=\mathbf{p}^{*}-\mathbf{b}_k,\quad k\in\{1,2\}.
\end{equation}
Vertically, we align the tops of $\mathcal{A}$ and $\mathcal{Q}$, since the object bottom is more likely to be occluded.

\paragraph{Hypothesis Refinement and Selection.}
Since each hypothesis aligns only a single corner, residual errors in position and orientation remain. With the asset initialized near the observed surface, we refine each hypothesis through point correspondences. Specifically, we match the Gaussian centers of $\mathcal{A}$ to the partial points $\mathcal{Q}$ using the Hungarian algorithm~\cite{hungarian}, followed by the Umeyama algorithm~\cite{umeyama} to refine the yaw and horizontal translation while keeping the scale fixed.
This aligns the asset with the observed surface while preserving its geometry through rigid transformation. 
Finally, we select the refined hypothesis whose bounding box $B_{\mathcal{A}}$ contains the most points in the horizontal plane.

\subsection{Asset-Level Gaussian Optimization (ALGO)}
\label{sec:algo}
The coarse alignment from SA$^3$ relies on partial observations, leaving residual errors in asset scale and pose, while the static Gaussians $\mathcal{G}_{\mathrm{sta}}$ also contain initialization errors. We refine both through differentiable rendering, using 2D predictions to constrain the 3D scene.
However, optimizing individual Gaussians can distort the complete asset geometry, as 2D supervision primarily constrains visible surfaces. To address this, ALGO treats each asset as a whole, refining its pose through rendering-based supervision and adjusting its scale through temporal regularization while preserving its complete shape.

\paragraph{Asset-Level Pose and Scale Optimization.}
We optimize each asset $\mathcal{A}$ through a shared rotation $\mathbf{R}_{\mathcal{A}}$ and translation $\mathbf{t}_{\mathcal{A}}$, rather than updating its Gaussians individually. The center and rotation of each Gaussian $G_i\in\mathcal{A}$ are transformed about the asset center $\mathbf{c}_{\mathcal{A}}$ as
\begin{equation}
\label{eq:pose}
\begin{aligned}
\boldsymbol{\mu}_i' &= \mathbf{R}_{\mathcal{A}}(\boldsymbol{\mu}_i-\mathbf{c}_{\mathcal{A}})+\mathbf{c}_{\mathcal{A}}+\mathbf{t}_{\mathcal{A}},\\
\mathbf{R}_i' &= \mathbf{R}_{\mathcal{A}}\mathbf{R}(\mathbf{r}_i),
\end{aligned}
\end{equation}
where $\mathbf{R}_{\mathcal{A}}=\mathbf{R}_z(\psi_{\mathcal{A}})$ denotes a yaw rotation about the $z$-axis, $\mathbf{t}_{\mathcal{A}}=[\Delta x_{\mathcal{A}},\Delta y_{\mathcal{A}},0]^{\top}$ is a horizontal translation, and $\mathbf{R}(\mathbf{r}_i)$ is the rotation matrix of Gaussian $G_i$.
We render the transformed assets into depth, semantic, and silhouette maps and supervise them with the corresponding 2D predictions within dynamic-class regions using L1, cross-entropy, and binary cross-entropy losses, respectively:
\begin{equation}
\mathcal{L}_{\mathrm{render}}=
\lambda_{\mathrm{depth}}\mathcal{L}_{\mathrm{depth}}+
\lambda_{\mathrm{sem}}\mathcal{L}_{\mathrm{sem}}+
\lambda_{\mathrm{sil}}\mathcal{L}_{\mathrm{sil}},
\end{equation}

where each $\lambda$ is a loss weight. To prevent the assets from drifting away from their partial observations $\mathcal{Q}$, we additionally impose a one-directional Chamfer distance:
\begin{equation}
\mathcal{L}_{\mathrm{part}}=
\frac{1}{|\mathcal{Q}|}
\sum_{\mathbf{q}\in\mathcal{Q}}
\min_{G_i\in\mathcal{A}}
\lVert\mathbf{q}-\boldsymbol{\mu}_i'\rVert_2.
\end{equation}
Since rotation and translation can compensate for each other's errors, we update them sequentially in each iteration, first $\mathbf{t}_{\mathcal{A}}$ and then $\mathbf{R}_{\mathcal{A}}$.

For scale optimization, assets of the same object may have inconsistent sizes across frames due to independent calibration in SA$^3$, despite having a constant physical size. We fit a 3D oriented bounding box to each asset and associate these boxes across frames using Kalman filter-based tracking~\cite{ab3dmot}, forming object tracks $\{\mathcal{O}_n\}_{n=1}^{N}$. We introduce a learnable scale factor $\eta_{\mathcal{A}}$ for each asset to uniformly scale its Gaussian centers about the asset center $\mathbf{c}_{\mathcal{A}}$. To enforce temporal scale consistency, we minimize the weighted variance of asset sizes within each track:
\begin{equation}
\mathcal{L}_{\mathrm{temp}}=
\frac{1}{N}\sum_{n=1}^{N}
\sum_{\mathcal{A}\in\mathcal{O}_n}
w_{\mathcal{A}}(\ell_{\mathcal{A}}-\bar{\ell}_n)^2,
\end{equation}
where $\ell_{\mathcal{A}}$ is the mean distance of the Gaussian centers from $\mathbf{c}_{\mathcal{A}}$ after scaling by $\eta_{\mathcal{A}}$, $\bar{\ell}_n=\sum_{\mathcal{A}\in\mathcal{O}_n}w_{\mathcal{A}}\ell_{\mathcal{A}}$ is the weighted mean size within track $n$, and $w_{\mathcal{A}}$ is the mask area normalized within the track, assigning greater weight to assets with more visual evidence.
The asset-level objective is
\begin{equation}
\mathcal{L}_{\mathrm{asset}}=
\mathcal{L}_{\mathrm{render}}+
\lambda_{\mathrm{part}}\mathcal{L}_{\mathrm{part}}+
\lambda_{\mathrm{temp}}\mathcal{L}_{\mathrm{temp}},
\end{equation}
where $\mathcal{L}_{\mathrm{render}}$ and $\mathcal{L}_{\mathrm{part}}$ provide pose supervision, while $\mathcal{L}_{\mathrm{temp}}$ encourages temporal scale consistency.

\newcommand{\cls}[1]{\rotatebox[origin=c]{90}{\footnotesize~#1~}}

\begin{table*}[!t]
\centering
\caption{\textbf{Occupancy estimation performance on the Occ3D-nuScenes~\cite{occ3d}.} “cons. veh.” and “driv. surf.” abbreviate construction vehicle and driveable surface, respectively.
The \textit{others} and \textit{other flat} classes are excluded, and the best result in each column is in \textbf{bold}.}
\label{tab:main_nusc}
\resizebox{0.9\textwidth}{!}{%
\begin{tabular}{l|cc|ccccccccccccccc}
\toprule
Method & IoU & mIoU
& \cls{barrier}
& \cls{bicycle}
& \cls{bus}
& \cls{car}
& \cls{\shortstack{cons.veh.}}
& \cls{motorcycle}
& \cls{pedestrian}
& \cls{\shortstack{traffic cone}}
& \cls{trailer}
& \cls{truck}
& \cls{\shortstack{driv.surf.}}
& \cls{sidewalk}
& \cls{terrain}
& \cls{manmade}
& \cls{vegetation} \\
\midrule
SelfOcc~\cite{selfocc}               & 44.05 & 10.54 & 0.15 & 0.66 & 5.46 & 12.54 & 0.00 & 0.80 & 2.10 & 0.00 & 0.00 & 8.25 & 55.49 & 26.30 & 26.54 & 14.22 & 5.60 \\
OccNeRF~\cite{occnerf}               & 46.43 & 10.81 & 0.83 & 0.82 & 5.13 & 12.49 & 3.50 & 0.23 & 3.10 & 1.84 & 0.52 & 3.90 & 52.62 & 20.81 & 24.75 & 18.45 & 13.19 \\
GaussianOcc~\cite{gaussianocc}       & 42.91 & 11.26 & 1.79 & 5.82 & 14.58 & 13.55 & 1.30 & 2.82 & 7.95 & 9.76 & 0.56 & 9.61 & 44.59 & 20.10 & 17.58 & 8.61 & 10.29 \\
GaussTR~\cite{gausstr}               & 44.54 & 13.26 & 2.09 & 5.22 & 14.07 & 20.43 & 5.70 & 7.08 & 5.12 & 3.93 & 0.92 & 13.36 & 39.44 & 15.68 & 22.89 & 21.17 & 21.87 \\
EasyOcc~\cite{easyocc}               & 38.86 & 15.96 & 1.85 & 8.18 & 16.66 & 22.12 & 1.01 & 7.74 & 14.74 & 12.84 & 0.98 & 13.76 & 55.91 & 27.96 & 22.73 & 15.77 & 17.20 \\
GaussianFlowOcc~\cite{gaussianflowocc} & 46.91 & 17.08 & 6.75 & 9.68 & 18.98 & 17.15 & 4.19 & 11.78 & 9.27 & 10.30 & 1.83 & 12.33 & 61.03 & 31.17 & 34.78 & 14.66 & 12.40 \\
ShelfOcc~\cite{shelfocc} + STCOcc~\cite{stcocc} & 56.14 & 22.87 & 13.98 & 11.36 & 25.27 & 25.80 & 7.25 & 16.61 & 12.91 & 13.42 & 5.37 & 17.15 & 68.01 & 34.66 & 42.73 & 25.63 & 22.89 \\
\midrule
\rowcolor[gray]{0.92}
A2O (Ours) + STCOcc~\cite{stcocc}    & \textbf{61.76} & \textbf{26.61} & \textbf{14.23} & \textbf{12.13} & \textbf{32.67} & \textbf{34.62} & \textbf{9.45} & \textbf{17.04} & \textbf{16.45} & \textbf{14.67} & \textbf{6.22} & \textbf{23.14} & \textbf{74.44} & \textbf{40.26} & \textbf{47.32} & \textbf{26.64} & \textbf{29.85} \\
\bottomrule

\end{tabular}}
\vspace{-2mm}
\end{table*}
\paragraph{Decoupled Scene Optimization.}
The static Gaussians $\mathcal{G}_{\mathrm{sta}}$ are shared across frames, whereas each dynamic asset is associated with a single frame. When rendered jointly, rendering losses in dynamic-object regions can also update static Gaussians along the same camera rays, causing distortions that persist across frames. To prevent this interference, we render the static Gaussians and dynamic assets separately.
We optimize all parameters of the static Gaussians individually using the same rendering losses as for the assets, but restricted to static-class regions. We denote the resulting objective by $\mathcal{L}_{\mathrm{sta}}$.
The overall objective is
\begin{equation}
\mathcal{L}=\mathcal{L}_{\mathrm{sta}}+\mathcal{L}_{\mathrm{asset}}.
\end{equation}

\subsection{Structure-aware Occupancy Splatting (SOS)}
\label{sec:splat}
Finally, we convert the optimized static Gaussians and dynamic assets into 3D semantic occupancy labels. Following prior work~\cite{gaussianflowocc}, we accumulate Gaussian contributions at each voxel to determine its occupancy and semantic class. However, treating all Gaussians equally can cause static Gaussian contributions to outweigh those of dynamic assets and produce thick ground surfaces due to accumulated depth noise. To address these issues, SOS imposes two structural constraints: dynamic assets take priority over static geometry to preserve object shapes, and the ground is constrained to a thin surface.

\paragraph{Dynamic-Priority Composition.}
To preserve dynamic object geometry, we prioritize dynamic assets over static Gaussians in overlapping voxels. We separately splat the static Gaussians $\mathcal{G}_{\mathrm{sta}}$ and the dynamic assets of frame $t$ onto a voxel grid in the corresponding ego coordinate system. Each Gaussian $G_i$ contributes to a voxel $v$ with a weight that decays with the Mahalanobis distance~\cite{mahalanobis} between its center $\boldsymbol{\mu}_i$ and the voxel center. The voxel density $\rho(v)$ is computed by accumulating opacity-weighted contributions, while semantic scores are accumulated using class probabilities derived from $\mathbf{f}_i$. Voxels with $\rho(v)\geq\tau$ are marked as occupied and assigned the class with the highest semantic score. The resulting static and dynamic occupancy grids are merged by assigning dynamic labels wherever both are occupied.

\paragraph{Ground Surface Constraint.}
To suppress ground thickness caused by accumulated depth noise, we constrain the ground to a thin surface.
Let $\rho_g(x,y,z)$ denote the ground density of the voxel at horizontal location $(x,y)$ and height $z$, computed from ground-class Gaussians in $\mathcal{G}_{\mathrm{sta}}$. For each vertical column, we select the height with the highest ground density:
\begin{equation}
z^{*}(x,y)=\arg\max_{z}\rho_g(x,y,z).
\end{equation}
We constrain ground occupancy to the vicinity of this height, leaving other static classes unchanged. This suppresses vertical spreading of ground occupancy while preserving local height variations such as slopes. Finally, we merge the resulting static occupancy grid with the dynamic grid to obtain the per-frame 3D semantic occupancy labels.
\section{Experiments}
\label{experiments}
\subsection{Experimental Setup}
\paragraph{Dataset.} We conduct experiments on Occ3D-nuScenes~\cite{occ3d}, a 3D semantic occupancy benchmark built on nuScenes dataset~\cite{nuscenes}. It provides voxel-wise occupancy annotations for 700 training scenes and 150 validation scenes. The input images have a resolution of $1600 \times 900$, and the occupancy grid covers $[-40, 40]$ m, $[-40, 40]$ m, and $[-1, 5.4]$ m with a voxel size of $0.4$ m. It contains 17 semantic classes and a free class.

\begin{table*}[t]
\centering
\caption{\textbf{Semantic occupancy annotation on Occ3D-nuScenes~\cite{occ3d}.} 
“cons. veh.” and “driv. surf.” abbreviate construction vehicle and driveable surface, respectively. The \textit{others} and \textit{other flat} classes are excluded, and the best result in each column is in \textbf{bold}.}
\label{tab:label_quality_nusc}
\resizebox{0.95\textwidth}{!}{%
\begin{tabular}{l|cc|ccccccccccccccc}
\toprule
Method & RayIoU & mIoU
& \cls{barrier}
& \cls{bicycle}
& \cls{bus}
& \cls{car}
& \cls{cons. veh.}
& \cls{motorcycle}
& \cls{pedestrian}
& \cls{traffic cone}
& \cls{trailer}
& \cls{truck}
& \cls{driv. surf.}
& \cls{sidewalk}
& \cls{terrain}
& \cls{manmade}
& \cls{vegetation} \\
\midrule
LangOcc~\cite{langocc}                 & -     & 12.04 & 2.73 & 7.21 & 5.78 & 13.92 & 0.51 & 10.80 & 6.42 & 8.67 & 3.24 & 11.02 & 42.10 & 12.44 & 27.17 & 14.13 & 14.55 \\
GaussianOcc~\cite{gaussianocc}         & 13.43 & 12.59 & 1.88 & 6.42 & 13.94 & 16.75 & 2.02 & 3.41 & 6.84 & 12.33 & 1.75 & 10.32 & 41.28 & 19.32 & 18.26 & 12.41 & 21.88 \\
PG-Occ~\cite{pgocc}                    & 13.92 & 15.15 & 4.33 & 7.31 & 23.63 & 26.42 & \textbf{11.38} & 6.33 & 2.74 & 5.79 & 3.07 & 17.29 & 37.81 & 19.29 & 20.85 & 19.02 & 21.92 \\
GaussianFlowOcc~\cite{gaussianflowocc} & 16.47 & 17.08 & 6.75 & 9.68 & 18.98 & 17.15 & 4.19 & 11.78 & 9.27 & 10.30 & 1.83 & 12.33 & 61.03 & 31.17 & 34.78 & 14.66 & 12.40 \\
AutoOcc-V~\cite{autoocc}   & -     & 20.92 & \textbf{12.70} & \textbf{10.45} & 7.81 & 20.42 & 5.79 & \textbf{17.58} & 18.50 & \textbf{24.25} & 4.23 & 12.88 & 55.54 & 24.23 & 27.14 & \textbf{35.62} & \textbf{36.61} \\
\midrule
\rowcolor[gray]{0.92}
A2O (Ours)                             & \textbf{24.12}     & \textbf{26.56} & 10.83 & 10.18 & \textbf{30.71} & \textbf{33.64} & 7.40 & 16.31 & \textbf{19.46} & 13.12 & \textbf{6.47} & \textbf{19.13} & \textbf{76.32} & \textbf{40.66} & \textbf{50.18} & 29.93 & 34.04 \\
\bottomrule
\end{tabular}}
\vspace{-1mm}
\end{table*}
\paragraph{Evaluation Protocol.}
We focus on the vision-only setting: all compared methods use only camera images, without LiDAR, 3D annotations such as ground-truth 3D bounding boxes, or 3D detectors trained on such annotations. We report the mean Intersection-over-Union (mIoU) across semantic classes and the class-agnostic IoU, which measures geometric quality alone. We also report RayIoU~\cite{sparseocc}, which evaluates the class and depth of the first occupied voxel along each query ray.

\paragraph{Implementation Details.}
All experiments are conducted on 4 NVIDIA RTX 3090 GPUs. 
Both $\mathcal{P}_{\mathrm{sta}}$ and $\mathcal{P}_{\mathrm{dyn}}$ are downsampled with a voxel size of 0.4\,m.
We optimize the Gaussian parameters of each scene for 1,000 iterations, with all loss weights in ALGO set to 1.
For occupancy splatting, we set the occupancy threshold to $\tau=0.03$ and apply the ground surface constraint to the drivable surface, sidewalk, and terrain classes.

\subsection{Main Results}
\paragraph{Model Performance.}
We first evaluate the effectiveness of the A2O labels for downstream occupancy prediction. Following the state-of-the-art auto-labeling method ShelfOcc~\cite{shelfocc}, we train STCOcc~\cite{stcocc} on these labels. Table~\ref{tab:main_nusc} compares the resulting model with self-supervised methods and other auto-labeling methods.
A2O + STCOcc significantly outperforms the latest methods, GaussianFlowOcc~\cite{gaussianflowocc} and ShelfOcc + STCOcc. Compared with the latter, it improves mIoU by 3.74\% and IoU by 5.62\%. In particular, dynamic objects such as bus and car gain 7.40\% and 8.82\% IoU, respectively, while driveable surface, sidewalk, and terrain improve by 6.43\%, 5.60\%, and 4.59\%. These results indicate that the more accurate geometry of dynamic objects and the static scene in the A2O labels carries over to the downstream model.

\paragraph{Annotation Quality.}
We evaluate the quality of the A2O labels by directly comparing them with the Occ3D~\cite{occ3d} ground truth. Table~\ref{tab:label_quality_nusc} compares them with the predictions of online self-supervised methods and the labels of the offline auto-labeling method AutoOcc-V~\cite{autoocc}. A2O achieves 24.12\% RayIoU and 26.56\% mIoU, outperforming AutoOcc-V by 5.64\% mIoU. The improvement is concentrated on large vehicles and ground surfaces, with gains of more than 13\% IoU on bus and car and more than 16\% IoU on driveable surface, sidewalk, and terrain. A2O provides complete shapes for distant or incomplete objects, where the lifted depth yields sparse and noisy points, which leads to the gains on vehicles. The gains on ground surfaces come from SOS, which keeps the ground as a thin surface.
\begin{table}[h]
\vspace{-2mm}
\centering
\caption{\textbf{Ablation study on the main components.}}
\label{tab:ablation_components}
\footnotesize
\setlength{\tabcolsep}{5pt}
\begin{tabular}{ccc|cc}
\toprule
SA$^3$ & ALGO & SOS & RayIoU & mIoU \\
\midrule
 & \checkmark & \checkmark & 14.61 & 19.58 \\
\checkmark &  & \checkmark & 22.88 & 24.73 \\
\checkmark & \checkmark &  & 17.41 & 24.70 \\
\midrule
\rowcolor[gray]{0.92}
\checkmark & \checkmark & \checkmark & \textbf{24.12} & \textbf{26.56} \\
\bottomrule
\end{tabular}
\vspace{-2mm}
\end{table}
\subsection{Ablation Study}
All ablation studies follow the evaluation setting of Table~\ref{tab:label_quality_nusc}, directly comparing generated labels with ground truth.
\paragraph{Contributions of Main Components.}
Table~\ref{tab:ablation_components} analyzes each component by removing it from A2O. Without SA$^3$, the assets are placed directly with the scale and pose output by SAM~3D~\cite{sam3d}, which decreases mIoU by 6.98\%. These predictions are not grounded in the metric scene, and the subsequent ALGO cannot recover from such misplacement. Without ALGO, the Gaussians of each asset are optimized individually and rendered jointly with the static Gaussians. mIoU drops by 1.83\%, as the per-Gaussian updates distort the shape of each asset. Without SOS, we directly adopt the voxelization of GaussianFlowOcc~\cite{gaussianflowocc}. While mIoU decreases only by 1.86\%, RayIoU drops by 6.71\%, as the static voxels covering the objects and the thick ground cause the rays to terminate before reaching the actual surfaces.

\begin{figure*}[h]
     \centering
    \includegraphics[width=0.97\linewidth]{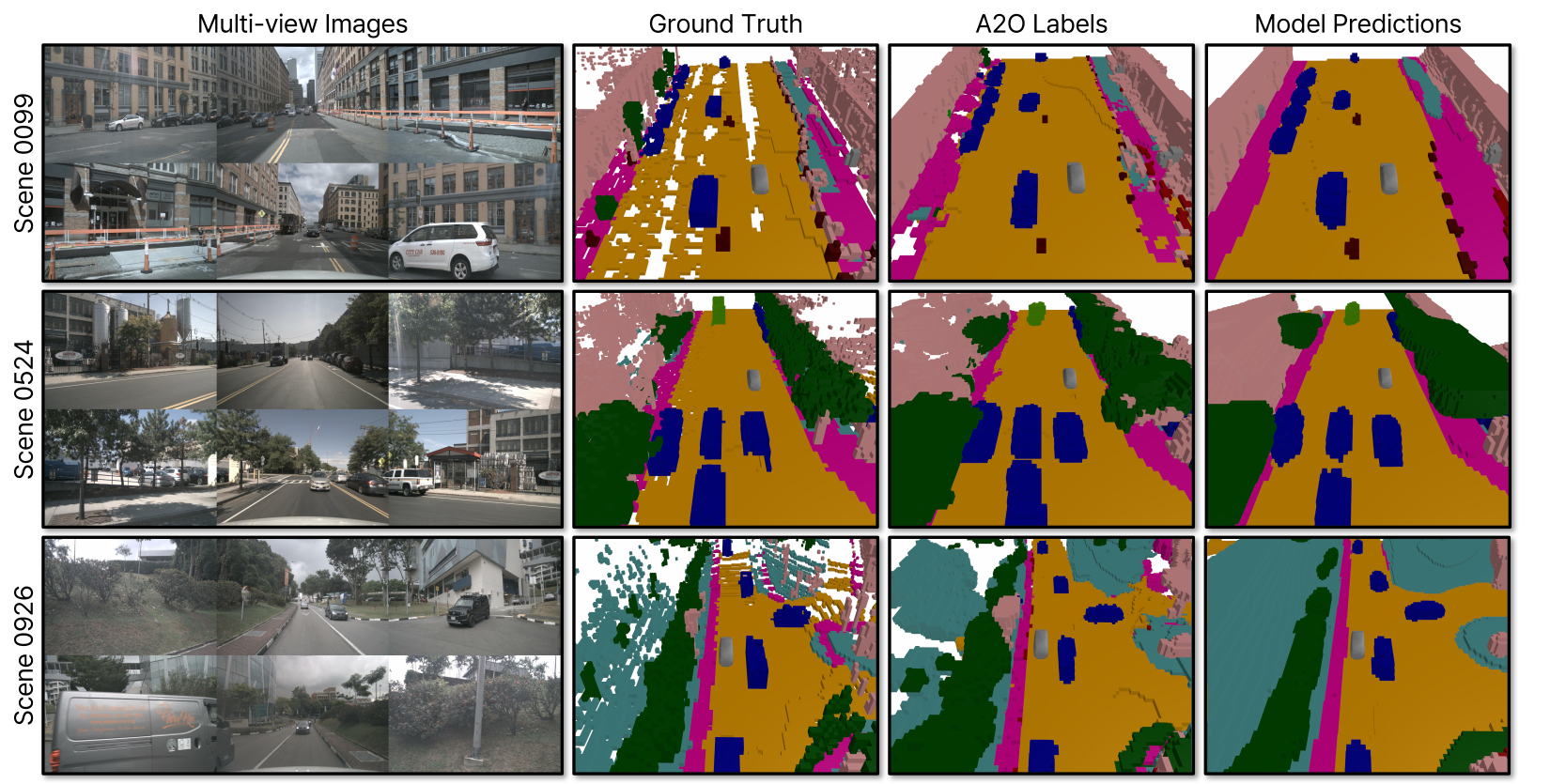}
    \caption{\textbf{Qualitative results on Occ3D-nuScenes.} Each row shows the multi-camera input images, occupancy ground truth, A2O-generated labels, and corresponding occupancy predictions. The gray vehicle in each occupancy view denotes the ego vehicle.}
    \label{fig:qualitative}
    \vspace{-4mm}
\end{figure*}

\begin{table}[h]
\vspace{-2mm}
\centering
\caption{\textbf{Ablation study on the components of SA$^3$.}}
\label{tab:ablation_sa3}
\footnotesize
\setlength{\tabcolsep}{5pt}
\begin{tabular}{ccc|cc}
\toprule
Scale Calib. & Anchored Hyp. & Refinement & RayIoU & mIoU \\
\midrule
           &            &            & 14.61 & 19.58 \\
\checkmark &            &            & 11.79 & 19.26 \\
\checkmark & \checkmark &            & 23.77 & 26.30 \\
\rowcolor[gray]{0.92}
\checkmark & \checkmark & \checkmark & \textbf{24.12} & \textbf{26.56} \\
\bottomrule
\end{tabular}
\vspace{-6mm}
\end{table}

\paragraph{Effect of SA$^3$ Components.}
Table~\ref{tab:ablation_sa3} analyzes each step of the coarse alignment, with ALGO and SOS kept unchanged in all rows. The first row is the setting without SA$^3$ in Table~\ref{tab:ablation_components}. With Scale Calibration alone, each asset is scaled uniformly by the ratio between the observed height of its partial points and its own height, while its position and yaw still follow the SAM~3D output. This decreases mIoU by 0.32\% and RayIoU by 2.82\%, as scaling incorrectly positioned assets can introduce erroneous occlusions along camera rays. Adding Surface-Anchored Pose Hypotheses, where the hypothesis covering more of the area occupied by the partial points is selected without refinement, improves mIoU by 7.04\%. This shows that anchoring the asset behind the observed surface is essential for placing it under partial observation. Finally, refining each hypothesis before selection brings a further gain of 0.26\% mIoU by correcting residual yaw and position errors, which can also be refined by the subsequent ALGO stage.

\begin{table}[h]
\vspace{-2mm}
\centering
\caption{\textbf{Ablation study on the components of ALGO.}}
\label{tab:ablation_algo}
\footnotesize
\setlength{\tabcolsep}{5pt}
\begin{tabular}{cc|cc}
\toprule
Asset-level Opt. & Decoupled Opt. & RayIoU & mIoU \\
\midrule
           &            & 22.88 & 24.73 \\
\checkmark &            & 23.80 & 26.21 \\
\rowcolor[gray]{0.92}
\checkmark & \checkmark & \textbf{24.12} & \textbf{26.56} \\
\bottomrule
\end{tabular}
\vspace{-4mm}
\end{table}

\paragraph{Effect of ALGO Components.}
Table~\ref{tab:ablation_algo} analyzes the components of ALGO, with SA$^3$ and SOS kept unchanged in all rows. The first row is the setting without ALGO in Table~\ref{tab:ablation_components}. Asset-Level Pose and Scale Optimization, which optimizes each asset as a whole through a shared rigid pose and a temporally consistent scale, improves mIoU by 1.48\%, as it prevents the 2D supervision from distorting the shape of each asset. Decoupled Scene Optimization, which renders the static Gaussians separately from the assets, adds a further 0.35\% mIoU, since the supervision for an object no longer updates the static Gaussians behind it.
\begin{table}[h]
\centering
\small
\caption{\textbf{Ablation study on coarse alignment methods.}}
\label{tab:ablation_alignment}
\vspace{-1mm}
\setlength{\tabcolsep}{5pt}
\renewcommand{\arraystretch}{0.9}
\begin{tabular}{l|cc}
\toprule
Method & RayIoU & mIoU \\
\midrule
Bounding-box alignment~\cite{any6d} & 16.99 & 20.89 \\
ICP~\cite{icp} & 19.17 & 21.26 \\
\midrule
\rowcolor[gray]{0.92}
SA$^3$ (Ours) & \textbf{24.12} & \textbf{26.56} \\
\bottomrule
\end{tabular}
\vspace{-6mm}
\end{table}
\paragraph{Comparison of Coarse Alignment Methods.}
Table~\ref{tab:ablation_alignment} compares SA$^3$ with bounding-box alignment~\cite{any6d} and ICP~\cite{icp}, with ALGO and SOS kept unchanged in all rows. Both methods use the same Scale Calibration as SA$^3$. SA$^3$ outperforms both methods in RayIoU and mIoU, as it places the unobserved part of each asset behind the observed surface. Implementation details of the compared methods are provided in the supplementary material.

\paragraph{Evaluation in Unobserved Regions.}
Table~\ref{tab:ablation_complete} evaluates the labels only in the regions not observed by the cameras in the current frame, i.e., the voxels inside the LiDAR mask but outside the camera mask of Occ3D~\cite{occ3d}. A2O is compared with a variant (Partial-only) that represents dynamic objects by Gaussians initialized from the partial points instead of assets. Details of this evaluation are provided in the supplementary material.
\begin{figure}[h]
\vspace{-2mm}
    \centering
    \includegraphics[width=0.85\columnwidth]{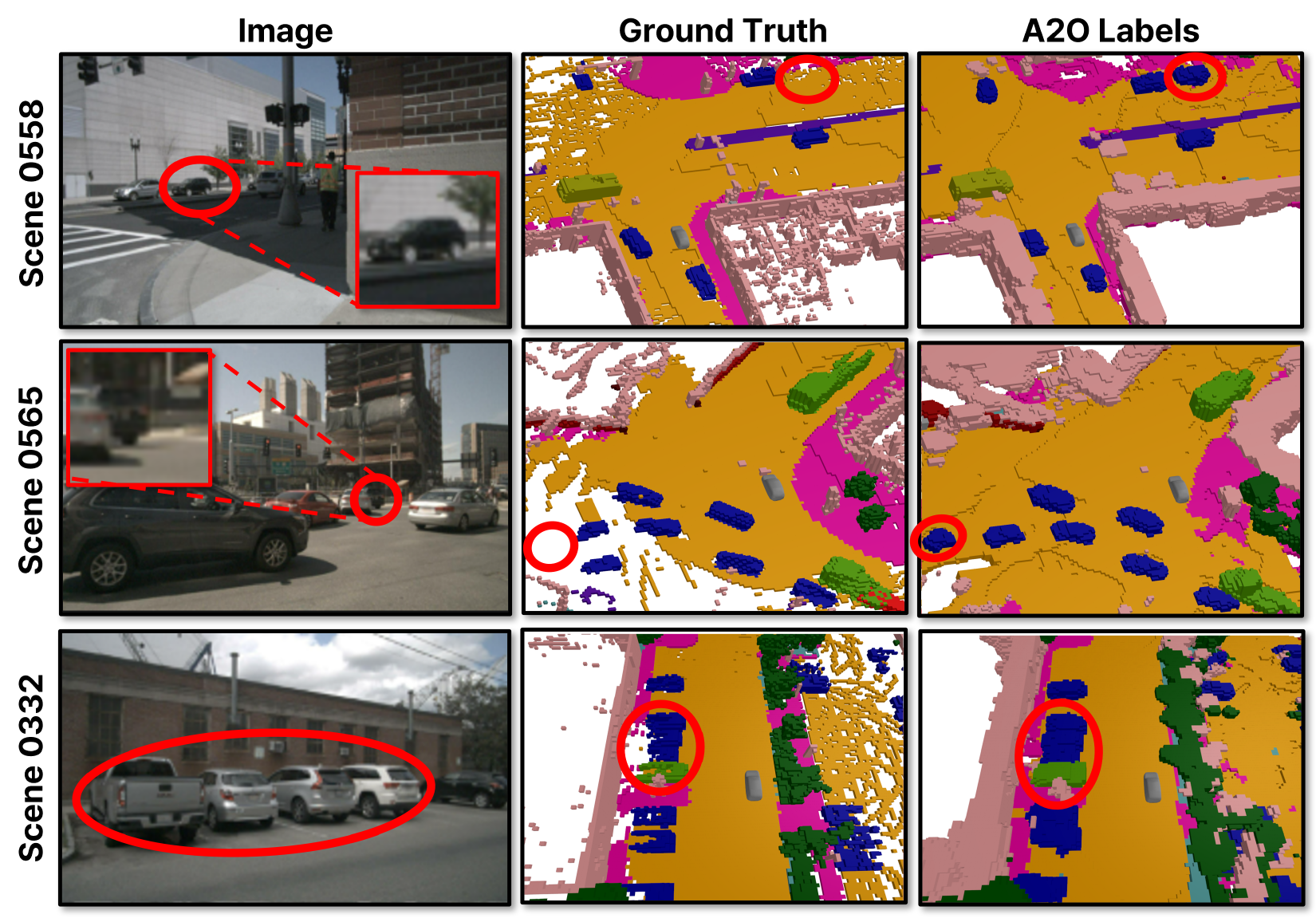}
    \caption{\textbf{Qualitative analysis of challenging cases.} Red circles highlight objects with limited visibility due to distance or occlusion, for which A2O recovers complete shapes even where the ground truth is incomplete.}
    \label{fig:qual_challenging}
    \vspace{-4mm}
\end{figure}
\subsection{Qualitative Results}
As shown in Fig.~\ref{fig:qualitative}, A2O recovers the complete shapes of partially observed objects and represents the ground as a thin surface. In Scene~0099, it also produces a continuous ground where the ground truth leaves gaps. The model trained on these labels inherits these properties. Figure~\ref{fig:qual_challenging} shows more challenging cases, where A2O recovers the complete shapes of distant or occluded objects, including those the ground truth misses (first two rows), and completes vehicles that the ground truth leaves incomplete (last row).
\begin{table}[h]
\centering
\caption{\textbf{Evaluation in unobserved regions.} mIoU$_\text{dyn}$ denotes
the mean IoU over the eight dynamic object classes.}
\label{tab:ablation_complete}
\vspace{-2mm}
\setlength{\tabcolsep}{4pt}
\renewcommand{\arraystretch}{1.0}
\resizebox{\columnwidth}{!}{
\begin{tabular}{l|c|cccccccc}
\toprule
Method & mIoU$_\text{dyn}$
 & \rotatebox{90}{car}
 & \rotatebox{90}{bus}
 & \rotatebox{90}{truck}
 & \rotatebox{90}{trailer}
 & \rotatebox{90}{cons. veh.}
 & \rotatebox{90}{pedestrian}
 & \rotatebox{90}{motorcycle}
 & \rotatebox{90}{bicycle} \\
\midrule
Partial-only & 12.72 & 24.65 & 13.28 & 11.40 & 0.65 & 3.46 & 23.87 & \textbf{16.28} & 8.17 \\
\midrule
\rowcolor{gray!15}
A2O (Ours) & \textbf{18.79} & \textbf{39.64} & \textbf{32.31} & \textbf{23.34} & \textbf{1.09} & \textbf{4.77} & \textbf{24.16} & 16.22 & \textbf{8.78} \\
\bottomrule
\end{tabular}}
\vspace{-4mm}
\end{table}
\section{Conclusions}
\label{conclusion}
Camera-based occupancy annotation has largely relied on reconstructing geometry from observed surfaces, which fails to recover the parts of dynamic objects hidden by occlusion and limited viewpoints. In this paper, we presented A2O, which addresses this gap by introducing complete object assets from image-to-3D models and aligning them with the scene in a coarse-to-fine manner. Our key insight is that partial observations, rather than defining the shape of an object, should serve as anchors for placing its complete shape in the scene. Extensive experiments on Occ3D-nuScenes validate this claim, demonstrating that asset-based annotation leads to substantial gains in both label quality and downstream occupancy prediction.

{
    \small
    \bibliographystyle{ieeenat_fullname}
    \bibliography{main}
}
\pdfsuppressptexinfo=-1
\clearpage
\setcounter{page}{1}
\maketitlesupplementary
\setcounter{section}{0}  %
\renewcommand{\thesection}{\Alph{section}}
We provide the implementation and evaluation details of A2O. In the following sections, we present additional experiments that further analyze the components of A2O and its generalization to another dataset. Our additional qualitative results and failure cases further illustrate the strengths and limitations of A2O.

\section{Implementation Details}
\subsection{Gaussian Initialization}

\paragraph{Static Gaussian Initialization.}
When constructing $\mathcal{P}_{\text{sta}}$, by voxel downsampling (Sec.~\ref{sec:init}), we compute the mean of the static points in each voxel and keep the point closest to this mean.
Then each $G_i \in \mathcal{G}_{\text{sta}}$ is initialized with its center $\boldsymbol{\mu}_i$ at this point, opacity $\alpha_i = 0.1$, and rotation $\mathbf{r}_i$ as the identity quaternion.
The isotropic scale $\mathbf{s}_i$ is set to the square root of the mean squared distance to the three nearest points.
The semantic logits $\mathbf{f}_i$ are initialized as a one-hot vector of the majority class within the voxel, and we omit the color (SH) coefficients.

\paragraph{Gaussian Asset Initialization.}
We initialize Gaussian assets for all instances of the eight dynamic classes, including stationary ones such as parked vehicles.
For the Gaussians in each asset, we use the rotations $\mathbf{r}_i$ and scales $\mathbf{s}_i$ predicted by the image-to-3D model~\cite{sam3d}, while positioning their centers $\boldsymbol{\mu}_i$ through SA$^3$ (Sec.~\ref{sec:sa3}).
The generated colors are discarded, the opacities $\alpha_i$ are reset to 0.1, and the semantic logits $\mathbf{f}_i$ are initialized as one-hot vectors of $y^j_{t,c}$.
If fewer than 16 points remain after noise removal during Scale Calibration, we consider the observation unreliable and discard the corresponding asset.
For each successfully aligned asset, the partial points in $\mathcal{Q}$ assigned to it by the Hungarian matching (Sec.~\ref{sec:sa3}) are converted into Gaussians with the same initialization as the static Gaussians. These partial Gaussians are attached to the asset and transformed by its shared pose and scale during ALGO (Sec.~\ref{sec:algo}). Dynamic points that are not assigned to any aligned asset are discarded.

\subsection{Coarse Alignment Baselines}
We describe the two baselines compared with SA$^3$ in Table~\ref{tab:ablation_alignment} of the main paper.
Both baselines take the asset scaled by the same Scale Calibration as SA$^3$, align it to the same partial points $\mathcal{Q}$, and are followed by the same ALGO and SOS.
\begin{itemize}
    \item \textbf{Bounding-box alignment.} Following the coarse object alignment of Any6D~\cite{any6d}, we fit oriented bounding boxes to the Gaussian centers of $\mathcal{A}$ and to $\mathcal{Q}$, and translate the asset so that the two box centers coincide.
    We then sample rotation angles and select the rotation that maximizes the IoU between the two bounding boxes.
    \item \textbf{ICP~\cite{icp}.} Starting from the SAM~3D output scaled by Scale Calibration, ICP alternates between establishing closest-point correspondences between the Gaussian centers of $\mathcal{A}$ and the points in $\mathcal{Q}$ and estimating the rigid transformation that minimizes the distances between the corresponding points, until convergence.
\end{itemize}
\begin{table}[h]
\centering
\caption{\textbf{Detailed ablation study on the components of ALGO.}
SA$^3$ and SOS are kept unchanged in all
rows.}
\label{tab:supp_algo}
\setlength{\tabcolsep}{5pt}
\begin{tabular}{cccc|cc}
\toprule
$\mathcal{L}_{\text{render}}$ & $\mathcal{L}_{\text{part}}$ &
$\mathcal{L}_{\text{temp}}$ & Decoupled & RayIoU & mIoU \\
\midrule
           &            &            &            & 22.88 & 24.73 \\
\checkmark &            &            &            &  23.56   & 25.88     \\
\checkmark & \checkmark &            &            & 23.71    & 26.08    \\
\checkmark & \checkmark & \checkmark &            & 23.80  & 26.21 \\
\midrule
\rowcolor[gray]{0.92}
\checkmark & \checkmark & \checkmark & \checkmark & \textbf{24.12} & \textbf{26.56} \\
\bottomrule
\end{tabular}
\vspace{-1mm}
\end{table}
\begin{table}[h]
\centering
\caption{\textbf{Comparison with depth-conditioned SAM~3D.} ALGO and SOS are kept unchanged in all rows.}
\label{tab:supp_sam3d_depth}
\setlength{\tabcolsep}{6pt}
\begin{tabular}{l|cc}
\toprule
Method & RayIoU & mIoU \\
\midrule
SAM~3D~\cite{sam3d}                            & 14.61 & 19.58 \\
SAM~3D~\cite{sam3d} + UniDepth~\cite{unidepth} & 21.45    & 22.87    \\
\midrule
\rowcolor[gray]{0.92}
SA$^3$ (Ours)                                  & \textbf{24.12} & \textbf{26.56} \\
\bottomrule
\end{tabular}
\vspace{-1mm}
\end{table}
\section{Evaluation Details}
\providecommand{\clsb}[1]{\rotatebox{90}{#1}}

\begin{table*}[h]
\centering
\caption{\textbf{Semantic occupancy annotation on SemanticKITTI~\cite{semantickitti}.}
All compared methods are retrained with their official code and evaluated
on the SemanticKITTI validation split (sequence 08) with the official
voxel ground truth. ``other-veh.'' and
``other-grnd.'' abbreviate other-vehicle and other-ground, respectively, and
the best result in each column is in \textbf{bold}.}
\label{tab:supp_kitti}
\resizebox{0.95\textwidth}{!}{%
\begin{tabular}{l|cc|ccccccccccccccccccc}
\toprule
Method & IoU & mIoU
& \clsb{road}
& \clsb{sidewalk}
& \clsb{parking}
& \clsb{other-grnd.}
& \clsb{building}
& \clsb{car}
& \clsb{truck}
& \clsb{bicycle}
& \clsb{motorcycle}
& \clsb{other-veh.}
& \clsb{vegetation}
& \clsb{trunk}
& \clsb{terrain}
& \clsb{person}
& \clsb{bicyclist}
& \clsb{motorcyclist}
& \clsb{fence}
& \clsb{pole}
& \clsb{traffic-sign} \\
\midrule
LangOcc~\cite{langocc}                 & 10.80 & 2.25 & 6.84 & 6.82 & 0.00 & \textbf{0.03} & 2.76 & 7.74 & 2.31 & 0.08 & 0.00 & 0.26 & 5.99 & 0.04 & 7.67 & 0.00 & 0.00 & 0.00 & 1.59 & 0.70 & 0.01 \\
GaussianOcc~\cite{gaussianocc} & 9.62 & 5.73 & 37.59 & 8.86 & 0.00 & 0.01 & 3.74 & 15.51 & 7.96 & 3.13 & 1.67 & 4.63 & 6.13 & 0.47 & 12.74 & 1.26 & 0.56 & \textbf{0.37} & 2.92 & 0.71 & 0.59 \\
PG-Occ~\cite{pgocc}                    & 12.18 & 3.84 & 11.35 & 10.66 & \textbf{0.28} & 0.00 & 5.45 & 12.93 & 3.02 & 2.90 & 1.53 & 3.08 & 6.92 & 0.00 & 10.45 & 0.77 & \textbf{1.07} & 0.00 & 1.11 & 0.16 & 1.21 \\
GaussianFlowOcc~\cite{gaussianflowocc} & 21.69 & 4.53 & 18.19 & 7.30 & 0.00 & 0.00 & 5.76 & 9.78 & 4.74 & 2.49 & 1.63 & 4.79 & 10.22 & 0.11 & 15.80 & 1.12 & 0.83 & 0.00 & 2.44 & 0.62 & 0.26 \\
\midrule
\rowcolor[gray]{0.92}
A2O (Ours)                             & \textbf{32.93} & \textbf{11.20} & \textbf{57.71} & \textbf{21.30} & 0.00 & 0.00 & \textbf{15.39} & \textbf{18.22} & \textbf{12.16} &\textbf{4.17} & \textbf{4.59} & \textbf{9.24} & \textbf{18.08} & \textbf{1.17} & \textbf{34.16} & \textbf{3.48} & 0.42 & 0.35 & \textbf{5.80} & \textbf{3.15} & \textbf{3.49} \\
\bottomrule
\end{tabular}}
\vspace{-1mm}
\end{table*}
\subsection{Evaluation in Unobserved Regions}
Table~\ref{tab:ablation_complete} of the main paper evaluates whether the
generated labels recover object geometry beyond the surfaces observed by the
cameras. Here we provide the details of this experiment: the evaluation
region, the Partial-only baseline, and the metric.
\paragraph{Visibility Masks.}
Occ3D~\cite{occ3d} provides two visibility masks for each frame:
\begin{itemize}
    \item \textbf{LiDAR mask} $\mathbf{M}_{\text{lidar}}$: computed from LiDAR
    points aggregated over multiple frames, where points of dynamic objects are
    aggregated in the coordinates of their ground-truth bounding boxes. It thus covers
    multiple sides of each object observed across the sequence.
    \item \textbf{Camera mask} $\mathbf{M}_{\text{cam}}$: marks only the voxels
    visible from the cameras in the current frame. Voxels behind the first
    occupied voxel along each camera ray are regarded as unobserved.
\end{itemize}
The standard protocol evaluates only voxels inside $\mathbf{M}_{\text{cam}}$.

\paragraph{Evaluation Region.}
We evaluate voxels in
$\mathbf{M}_{\text{lidar}} \land \lnot \mathbf{M}_{\text{cam}}$, i.e., voxels
that are observed by the aggregated LiDAR points, and thus have ground-truth labels, but are not visible from the cameras in the current frame.
This measures how well the labels recover geometry that cannot be directly
observed from the current camera images.

\paragraph{Partial-only Baseline.}
Partial-only removes the generated assets from A2O and represents each
dynamic instance solely by Gaussians initialized from its partial points
$\mathcal{Q}$. Without the assets, SA$^3$ and the asset-level optimization of
ALGO are not applicable, so these Gaussians are optimized individually. All
other components are kept identical to A2O.

\paragraph{Metric.}
To assess reconstruction quality for dynamic objects, we report IoU for the eight dynamic classes and their mean
$\text{mIoU}_{\text{dyn}}$. The generated labels are directly compared with the ground truth.

\section{Additional Experimental Results}

\subsection{Detailed Ablation Study on ALGO}

Table~\ref{tab:supp_algo} extends Table~\ref{tab:ablation_algo} of the main
paper by decomposing Asset-Level Pose and Scale Optimization into its loss
terms, $\mathcal{L}_{\text{render}}$, $\mathcal{L}_{\text{part}}$, and
$\mathcal{L}_{\text{temp}}$. The first row optimizes individual Gaussians with the rendering losses, i.e., without ALGO. $\mathcal{L}_{\text{render}}$ improves mIoU by 1.15\%,
$\mathcal{L}_{\text{part}}$ by a further 0.20\%, and $\mathcal{L}_{\text{temp}}$
by 0.13\%, showing that each term contributes to the final performance.

\subsection{Comparison with Depth-Conditioned SAM~3D}

SAM~3D~\cite{sam3d} can optionally take a scene point map as an  additional input to estimate the scale and pose of each generated asset. We evaluate whether this option can serve as an alternative to SA$^3$ for placing the assets in the scene, and report the results in Table~\ref{tab:supp_sam3d_depth}.

\paragraph{Setting.}
We provide SAM~3D with a point map back-projected from the metric depth map of UniDepth~\cite{unidepth}, the same depth model used to construct $\mathcal{P}$. This allows SAM~3D to predict asset scale and pose in metric space, which we directly use for asset placement without SA$^3$.
The first row of Table~\ref{tab:supp_sam3d_depth}, which uses SAM~3D without the point map, corresponds to the setting without SA$^3$ in Table~\ref{tab:ablation_components} of the main paper.

\paragraph{Results.}
As shown in Table~\ref{tab:supp_sam3d_depth}, metric depth improves SAM~3D by
3.29\% mIoU but still falls behind SA$^3$ by 3.69\% mIoU. Although the depth map provides metric scale, the predicted layout still requires alignment with the scene.
\begin{figure*}[h]
    \centering
    \includegraphics[width=0.95\linewidth]{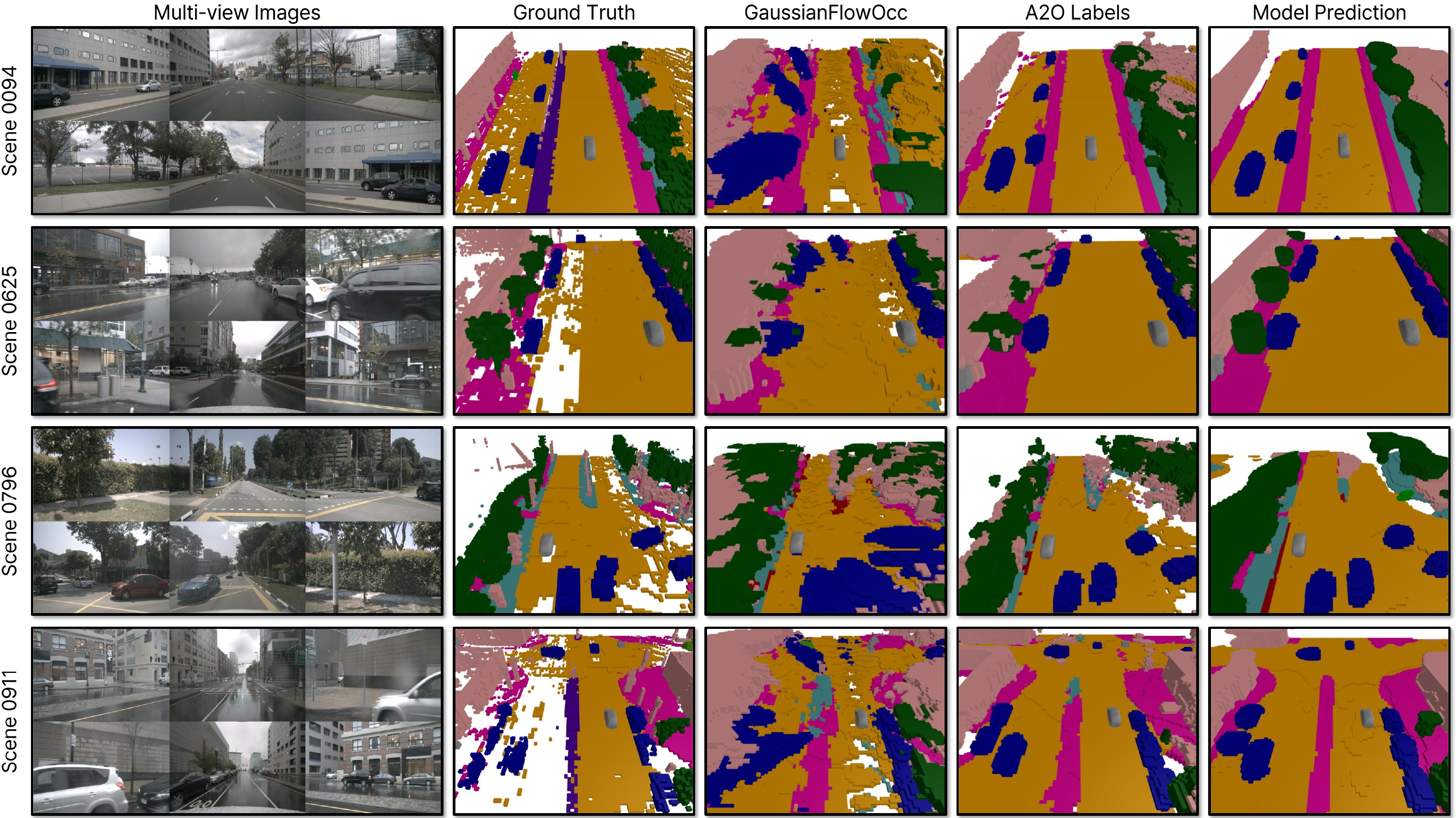}
    \caption{\textbf{Additional qualitative results on Occ3D-nuScenes.} Each row shows one scene. From left to right: multi-camera input images, occupancy ground truth, GaussianFlowOcc~\cite{gaussianflowocc} predictions, A2O-generated labels, and predictions of STCOcc trained on A2O labels. The gray vehicle in each occupancy view denotes the ego vehicle.}
    \label{fig:supp_qual}
\end{figure*}

\begin{figure*}[h]
    \centering
    \includegraphics[width=0.95\linewidth]{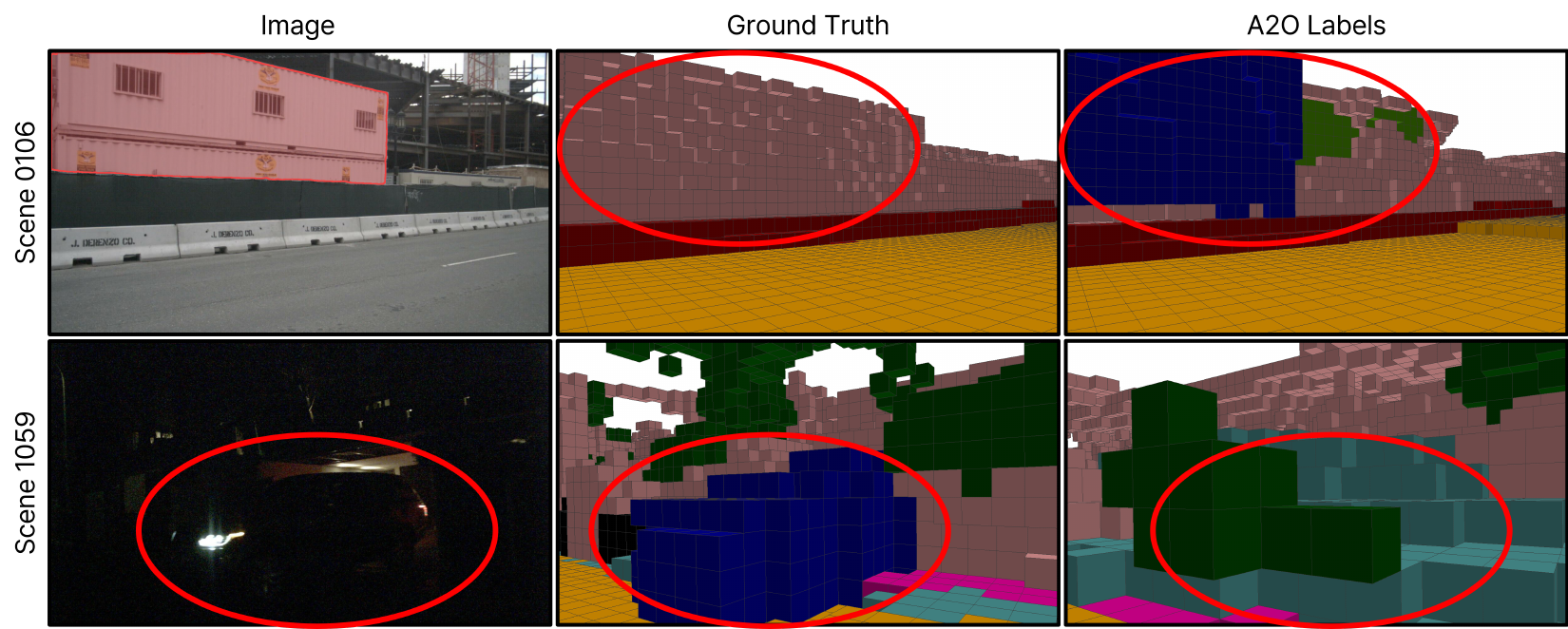}
    \caption{\textbf{Failure cases of A2O.} From left to right: input image, occupancy ground truth, and A2O-generated labels. The instance mask predicted as \textit{car} is overlaid on the first-row image, and red circles mark the failure regions. \textit{First row:} incorrect semantic class. \textit{Second row:} missing instance mask.}
    \label{fig:supp_failure}
\end{figure*}
\subsection{Results on SemanticKITTI}
To examine whether A2O generalizes beyond nuScenes~\cite{nuscenes}, we further evaluate it on SemanticKITTI~\cite{semantickitti}, which differs in camera configuration and driving environment.
\paragraph{Dataset.}
SemanticKITTI provides semantic scene completion annotations built on the KITTI odometry benchmark. Following the official split, sequences 00--07 and 09--10 are used for training, and sequence 08 (815 frames) is used for evaluation. The occupancy grid covers $[0, 51.2]$\,m, $[-25.6, 25.6]$\,m, and
$[-2, 4.4]$\,m with a voxel size of $0.2$\,m, resulting in a
$256 \times 256 \times 32$ grid with 19 semantic classes.
\paragraph{Setting.}
We directly compare the generated labels with the ground truth on the validation
set. Since SemanticKITTI does not provide a camera visibility mask, evaluation
is conducted over all voxels with valid ground-truth labels, including those
occluded or outside the camera's field of view. We compare A2O with LangOcc~\cite{langocc}, GaussianOcc~\cite{gaussianocc},
PG-Occ~\cite{pgocc}, and GaussianFlowOcc~\cite{gaussianflowocc}. Since none of these methods report results on SemanticKITTI, we train them on the training sequences using their official code. AutoOcc-V~\cite{autoocc} is excluded from this comparison, as its code was not publicly available.%

\paragraph{Results.}
As shown in Table~\ref{tab:supp_kitti}, A2O achieves 32.93\% IoU and 11.20\% mIoU, outperforming the best competing method by 11.24\% in IoU and 5.47\% in mIoU.

\section{Additional Qualitative Results}

\subsection{Qualitative Results on Occ3D-nuScenes}

Fig.~\ref{fig:supp_qual} provides additional qualitative comparisons on four scenes of Occ3D-nuScenes~\cite{occ3d}.

\subsection{Failure Cases}
Fig.~\ref{fig:supp_failure} shows representative failure cases of A2O, one
per row.

\paragraph{Incorrect Semantic Class.}
In the first row, a region annotated as manmade in the ground truth is labeled
as car. Here, the segmentation model~\cite{groundedsam} misclassifies a building structure at a
construction site as a car, and the asset inherits this incorrect class from
its instance mask.

\paragraph{Missing Instance Mask.}
In the %
second row, a car present in the ground truth is absent from the
resulting labels. Since assets are generated only for objects with instance
masks, the car is not reconstructed when the segmentation model fails to
detect it in the dark nighttime image.

\end{document}